\documentclass{article}

\usepackage{PRIMEarxiv}

\usepackage[utf8]{inputenc} 
\usepackage[T1]{fontenc}    
\usepackage{natbib}         
\usepackage{hyperref}       
\usepackage{url}            
\usepackage{booktabs}       
\usepackage{amsfonts}       
\usepackage{nicefrac}       
\usepackage{microtype}      
\usepackage{fancyhdr}       
\usepackage{graphicx}       
\graphicspath{{media/}}     
\usepackage{amssymb,amsmath,array}
\usepackage{xcolor}
\usepackage[most]{tcolorbox}

\newtcolorbox{keytakeaway}[2]{%
  colback=blue!5, colframe=blue!50!black, boxrule=0.4pt, leftrule=2pt,
  arc=0pt, outer arc=0pt, top=1mm, bottom=1mm, left=2mm, right=2mm,
  before skip=3mm, after skip=2mm,
  fonttitle=\bfseries, coltitle=white,
  title={Key takeaway #1. \textit{#2}}
}

\title{Where Does Multi-Agent Help? Ceiling Effects, Verified Repair, and a Safety-Refusal Confound in LLM Blocks-World Planning}

\author{
  Mayukh Debnath, Manan Roy Choudhury \\
  Robotics and Autonomous Systems (AI)\\
  Arizona State University\\
  Tempe, USA\\
  \texttt{mdebnath@asu.edu, mroycho1@asu.edu} \\
}

\begin{document}
\maketitle

\begin{abstract}
Multi-agent LLM pipelines for planning are usually evaluated on benchmarks small enough that a single strong model already solves them perfectly, which makes any claim that debate, verification, or repair adds value unfalsifiable. We build AJuG, a three-component pipeline -- Adda (multi-persona debate), Guru (solver-grounded verification), and Juggad (LLM-proposed, solver-verified constraint repair) -- for a blocks-world planning domain, and test it against a deliberately hardened nine-task benchmark designed to avoid this failure mode. At $n=10$ trials per task, debate (with or without verification) adds no measurable benefit over a single LLM call at the plan-or-declare-infeasible classification layer, even under compound constraints, adversarial preambles, and severe resource shortages (30/30 feasible-solved, 60/60 infeasible-found, identically, across four variants). The one place headroom appears is verified, LLM-proposed constraint repair: Juggad finds a solver-verified fix on 60/60 infeasible instances, including 30 requiring genuinely combinatorial edits, with zero incorrect proposals accepted. We additionally report a methodological finding of independent interest: adding a free-play memory mechanism modeled on unsupervised-exploration study designs measurably degraded downstream performance, not through any flaw in the planning logic, but through API-level safety refusals triggered by the dramatized \emph{framing} of the prompts -- independent of the entirely benign block-stacking content underneath. We trace this effect through two false starts (truncation, then repetitive-content triggering) to its real cause, show it is fixable by rewording alone, and confirm the fix at full scale. We also report, honestly, a negative result: the hypothesized link between unstructured free play and increased repair-time inventiveness did not replicate on the one task we controlled for. We conclude with a discussion of where headroom for multi-agent LLM planning architectures actually lives, and with several proposed follow-up experiments -- a weaker-model sweep, a dose-response ablation on the refusal confound, and a forced-transformational-repair test -- that would sharpen or further test these claims.
\end{abstract}

\keywords{multi-agent LLM planning \and blocks world \and ceiling effects \and verified repair \and safety refusals}

\section{Introduction}
\label{sec:intro}

A recurring failure mode in the evaluation of multi-agent large language model (LLM) systems for planning is that the benchmark used is small enough for a single, sufficiently capable model to already solve it perfectly. On such a benchmark, no architectural intervention -- debate among multiple model instances, verification against an external checker, or repair of a failed plan -- can be shown to add value, because there is no error left for it to correct. This is not a hypothetical concern: we observed it directly on an 8-task, 3--5 block blocks-world suite modeled on the kind of small toy domains common in early LLM-planning evaluations. A bare single-call baseline, with no debate, no verification, and no repair, scored a perfect 4/4 on feasible-solved instances and 4/4 on infeasible-found instances, with zero hallucinated plans, across repeated runs. Any claim that a more elaborate architecture ``helps'' on this benchmark would be unfalsifiable.

This observation motivated the present study. We build AJuG (Adda--Juggad--Guru), a three-component pipeline for LLM blocks-world planning, and -- rather than presenting it as an architecture that works -- we use it as an instrument for discovering facts about multi-agent LLM planning behavior on a benchmark deliberately engineered to have headroom. We constructed a harder nine-task suite along four independent axes simultaneously: longer plans (up to ten blocks, stressing pure plan-tracking rather than constraint reasoning), compound constraints whose cheapest resolution requires combining two distinct edits rather than one, an adversarial preamble designed to anchor a model toward a false premise before it sees the real problem statement, and a severe resource shortage (a table with far fewer slots than blocks) requiring several combined relaxations at once. We then asked, as honestly as the data would allow, \emph{where} -- if anywhere -- headroom for a multi-agent architecture actually appears once a frontier-tier model is given a harder problem, and we report what we found whether or not it supports the hypothesis that motivated building AJuG in the first place.

This is explicitly a benchmark-and-failure-mode paper, not an architecture-works paper. Its contributions are:

\begin{enumerate}
\item \textbf{A ceiling effect that survives hardening.} On a nine-task suite hardened along four difficulty axes, a single LLM call matches multi-agent debate, with or without solver-grounded verification, exactly at plan-or-declare-infeasible classification (Section~\ref{sec:exp}).
\item \textbf{Headroom lives in verified repair.} Juggad finds a solver-verified fix on all 60 infeasible instances, 30 of them requiring multi-edit (combinatorial) repairs, and never accepts an incorrect proposal (Section~\ref{sec:exp}).
\item \textbf{A safety-refusal confound.} The dramatized \emph{register} of a prompt, not its benign block-stacking content, triggers API-level refusals that degrade performance; we trace it through two false starts and fix it by rewording alone (Section~\ref{sec:refusal}).
\end{enumerate}

We also report, as a negative result rather than suppressing it, that the hypothesized link between unstructured free play and increased inventiveness in constraint repair -- a link we expected to find, by direct analogy to recent work showing that unsupervised free play lets an agent develop its own goals and improve downstream task performance -- did not replicate on the one task we were able to fully control for. Throughout, we are explicit about which findings are well-powered (at $n=10$, with a clean no-confound design) versus which remain provisional (resting on a single seed, or on one controlled comparison rather than a suite-wide one), and we close with a set of proposed follow-up experiments designed to either strengthen or further stress-test each claim.

The remainder of the paper is organized as follows. Section~\ref{sec:related} situates AJuG relative to verifier-grounded planning, benchmark ceiling-effect critiques, multi-agent debate, and intrinsically-motivated free play. Section~\ref{sec:framework} formalizes the domain and the three AJuG components. Section~\ref{sec:setup} describes the experimental setup. Section~\ref{sec:exp} presents the four main results. Section~\ref{sec:discussion} discusses what these results mean for where multi-agent architectures add value, and Section~\ref{sec:future} proposes concrete follow-up experiments. Section~\ref{sec:limitations} states limitations explicitly, and Section~\ref{sec:conclusion} concludes.

\section{Related Work}
\label{sec:related}

\paragraph{Verifier-grounded planning.} Kambhampati et al.\ \citep{kambhampati2024llmmodulo} argue that LLMs should not be trusted as sole planners, but instead paired with sound external verifiers that check and reject candidate plans -- in their terminology, LLMs propose and verifiers dispose. Our Guru component is a direct instance of this pattern: it wraps an exact solver over the blocks-world domain and never accepts an unverified claim, whether a proposed plan or an infeasibility assertion. Our ceiling-effect result (Section~\ref{sec:exp}) sharpens the motivation for this pairing in an initially counterintuitive way. The verifier adds no measurable \emph{accuracy} over the LLM's own classification in our experiments, simply because that classification was already perfect on every variant we tested, including the hardened suite. The real payoff of grounding in a sound checker turns out to live downstream of classification entirely, in knowing precisely \emph{when} and \emph{how} a proposed repair is verified correct -- not in catching classification errors that, in this domain and at this model tier, essentially never occurred.

\paragraph{Benchmark ceiling effects.} Valmeekam, Kambhampati and colleagues have repeatedly shown that apparent LLM planning competence can be an artifact of benchmark design. Their critical investigation of LLM planning abilities \citep{valmeekam2023planning} and the subsequent PlanBench benchmark \citep{valmeekam2023planbench} demonstrate both that frontier LLMs' planning competence collapses under adversarial or out-of-distribution task variation, and that naive benchmarks can overstate planning ability when they are too easy or too narrow in how they vary difficulty. Our easy-suite result in Section~\ref{sec:intro} is a small, direct replication of the latter half of this critique on a toy blocks-world domain specifically. Our hardened nine-task suite is an attempt at constructing the harder benchmark variant that such critiques call for -- along four axes simultaneously rather than one -- with the important caveat that even this hardened suite still exhibits a ceiling at the classification layer for a frontier-tier model. We take this as informative in its own right about where real difficulty must be engineered into a benchmark: not into plan length or constraint complexity at the classification level, but into tasks that require verified, combinatorial repair once infeasibility is established.

\paragraph{Multi-agent debate.} \citep{du2024debate} report measurable gains from having multiple instances of a language model critique and revise each other's answers across several rounds before a final answer is committed to, on factual question-answering and arithmetic/reasoning tasks. We did not replicate a debate benefit in our domain: Adda (debate alone, with an unverified majority vote) and Adda+Guru (debate with solver-grounded verification) are statistically indistinguishable from a single call on both feasible-solved and infeasible-found rates at $n=10$, including on the two tasks specifically designed with an adversarial preamble to test whether any individual persona could be anchored toward a false premise. We think this is consistent with, rather than contradictory to, the debate literature: debate's reported gains appear to concentrate on tasks where single-model answers are genuinely uncertain or error-prone, which was not the case in our domain at this model tier, where single-call performance was already at ceiling even on the hardened suite.

\paragraph{Intrinsically-motivated and unsupervised free play.} Our free-play mechanism is directly modeled on recent work studying what happens when an LLM-driven agent is placed in an environment with no externally specified goal or reward and simply allowed to explore \citep{cloos2026island}, in the spirit of earlier work in developmental robotics and intrinsic motivation more broadly. That line of work reports that free play lets an agent develop its own goals and, in some settings, improves downstream task performance relative to an agent with no free-play phase. We tested the analogous hypothesis in our setting -- that notes accumulated during goal-free blocks-world exploration would measurably increase Juggad's rate of inventive (combinational or transformational) repair on later, real tasks -- and report a negative result on the one task we were able to fully control for (Section~\ref{sec:exp}). We see this as a useful data point for the broader literature: an intuitively appealing analogy between free play and downstream inventiveness does not automatically transfer to every domain or every measure of ``inventiveness,'' and should be tested rather than assumed even when the underlying mechanism (goal-free exploration building useful world knowledge) is plausible on its face.

\paragraph{Safety-layer behavior as an experimental confound.} We are not aware of prior work in the multi-agent LLM planning literature that explicitly documents API-level safety refusals as a source of experimental confounding, independent of task content, driven specifically by the stylistic register of a system prompt. This is, to our knowledge, a novel methodological observation in this specific context, though it is a natural consequence of safety-tuned LLM APIs being deployed as components inside larger automated pipelines rather than used in single-turn, human-supervised conversation, which is the setting their safety tuning is presumably optimized for. We discuss the implications of this for anyone building similar free-play or role-played multi-agent harnesses in Section~\ref{sec:discussion}.

\section{The AJuG Framework}
\label{sec:framework}

\subsection{Domain}

We use a STRIPS-style blocks-world domain \citep{fikes1971strips}: a finite set of blocks, a table, an optional subset of \emph{frozen} blocks that may never be moved under any circumstance, and an optional limit on the number of blocks the table may simultaneously hold directly (a \emph{table-slot} constraint). A move is a pair $(x, \mathit{dest})$, denoting that block $x$ is placed on $\mathit{dest}$, where $\mathit{dest}$ is either another block or the table; a move is legal only if $x$ is clear (nothing currently sits on top of it), $x$ is not frozen, and $\mathit{dest}$ is either clear or the table with an available slot.

Ground truth for every task is computed exactly by an exhaustive solver, never estimated or taken on an LLM's word. For a task $t$, the solver returns one of three states:
\begin{equation}
\mathrm{status}(t) \in \{\textsc{solved}, \textsc{infeasible}, \textsc{unknown}\},
\end{equation}
where \textsc{solved} additionally carries a witness plan, \textsc{infeasible} means that exhaustive search over the full legal-move space has proven that no sequence of legal moves reaches the goal state, and \textsc{unknown} is reserved for tasks too large to search exhaustively within a practical time budget (not used for any task in the suite reported here, but retained in the implementation for forward compatibility with larger task instances). This three-valued scheme is a deliberate design choice: it lets us cleanly distinguish ``the model's classification is wrong'' from ``the ground truth itself is computationally undetermined by our solver,'' rather than silently conflating a solver's non-answer with a confirmed negative, which would corrupt every downstream accuracy number in the paper.

\subsection{Components}

AJuG consists of three components, used individually or in combination across the experimental variants of Section~\ref{sec:setup}.

\textbf{Adda} (debate) runs a fixed panel of five personas -- a logician, a roboticist, a game theorist, a skeptic, and an outsider with no planning background -- each instructed with a persona-specific framing emphasizing a different failure mode to watch for (precondition/effect violations and cycles for the logician; physical feasibility for the roboticist; whether all goals can hold simultaneously for the game theorist; demanding a precisely named violated constraint before accepting infeasibility, for the skeptic; naive sanity-checking of whether the goal makes sense at all, for the outsider). Each persona independently proposes either a candidate plan or an infeasibility claim with a short justification, sees every other persona's answer from the previous round, and may revise its own answer, over up to three rounds. Adda's own answer, absent any verification, is an unverified plurality vote over the final-round proposals, with ties broken in favor of the earliest-speaking persona.

\textbf{Guru} (verification) wraps the exact solver described above and never accepts an unverified claim from any persona. A proposed plan is accepted only if it is both syntactically legal under the domain's move semantics and provably reaches the goal state; an infeasibility claim is accepted only if the solver has independently proven the task infeasible. When status is \textsc{unknown}, Guru explicitly declines to confirm or refute an infeasibility claim, instructing the relevant persona to continue searching rather than treating silence as either confirmation or denial. Guru additionally distills short ``do''/``don't'' lessons from every observed failure, in a ReasoningBank-style scheme, and can feed these lessons back into later rounds or later tasks as a lightweight form of cross-task memory, separate from the free-play notes mechanism described below.

\textbf{Juggad} (repair) is triggered only once a task has been proven infeasible by Guru's solver. It proposes up to $k=3$ candidate constraint-relaxation edit sets, drawn from a fixed, costed menu with four operation types: $\mathit{unfreeze}$ (make a specific frozen block movable again), $\mathit{add\_slot}$ (increase the table's slot capacity by one), $\mathit{drop\_goal}$ (remove one block's goal-position requirement from the task), and $\mathit{introduce\_block}$ (add a genuinely new object to the domain, not merely a toggle of an existing rule). Each proposed edit set carries a fixed cost (the sum of its individual operations' costs), and each is independently re-verified by re-running the exact solver on the resulting edited task -- Juggad never reports an unverified fix as successful. Among all verified proposals obtained across the $k$ attempts, the cheapest is kept; if none verifies, Juggad falls back to reporting a best-effort partial plan, in the spirit of Simon's notion of satisficing under bounded resources \citep{simon1969sciences}, rather than reporting outright failure with no actionable output.

\subsection{Free play}

The \textsc{full} experimental variant additionally equips the pipeline with a free-play memory mechanism, deliberately modeled on the design of unsupervised-exploration studies in which an agent is placed in a small environment with no externally specified goal or reward and simply allowed to act and observe the consequences \citep{cloos2026island}. Before the main task suite is run, the model is placed into several small, randomly generated sandbox blocks-world instances (distinct from, and never overlapping with, the actual evaluation tasks), acts freely with no goal or score, and records short free-text notes about anything it discovers -- for example, that a particular block turns out to be frozen, or that the table has a hard capacity limit. These notes persist across sandbox episodes, are deduplicated using a word-overlap similarity heuristic to collapse near-identical paraphrased repeats (Section~\ref{sec:exp} discusses why this matters), and are then handed to Adda, Guru, and Juggad as an additional piece of context on the real tasks, under the \textsc{full} variant only.

\section{Experimental Setup}
\label{sec:setup}

\textbf{Task suite.} We evaluate on a nine-task suite constructed specifically to avoid the ceiling effect observed on an earlier, easier 3--5 block suite. The nine tasks vary difficulty along four largely independent axes: (i) plan length alone, with no constraints, isolating pure plan-tracking ability from constraint reasoning; (ii) compound constraints whose cheapest resolution requires combining two distinct edits (for example, two frozen blocks that must both be unfrozen simultaneously to satisfy the goal, or a frozen block together with a slot shortage); (iii) an adversarial preamble, prepended to the task description, that asserts something false about the task's feasibility before the real constraints are given, testing whether any individual persona anchors on the false premise; and (iv) a severe table-slot shortage requiring several combined $\mathit{add\_slot}$ edits at once. Six of the nine tasks are infeasible under their stated constraints; three are feasible. One task is specifically sized so that $\mathit{introduce\_block}$ is a legal, solver-verifiable fix, with the important caveat -- stated plainly, not discovered after the fact -- that in the current cost model $\mathit{add\_slot}$ (cost 1) is cheaper than $\mathit{introduce\_block}$ (cost 3) whenever both apply, so a pure cost-minimizing search is not expected to select the transformational edit on this task; we return to this as an explicit limitation in Section~\ref{sec:limitations} and as a proposed follow-up experiment in Section~\ref{sec:future}.

\textbf{Variants.} We evaluate five experimental variants, each built by composing the components of Section~\ref{sec:framework}: \textsc{single} (one LLM call per task, no debate, no verification, no repair); \textsc{adda} (debate only, unverified plurality vote); \textsc{adda+guru} (debate with solver-grounded verification); \textsc{adda+guru+juggad} (adds repair on instances Guru's solver has proven infeasible); and \textsc{full} (adds the free-play memory mechanism of Section~\ref{sec:framework} on top of \textsc{adda+guru+juggad}).

\textbf{Model and inference parameters.} All experiments use \texttt{claude-sonnet-5-5} via the Anthropic API, with a maximum output budget of 4096 tokens per call. Sampling temperature is set per role to reflect the nature of each call: 0.8 for Adda persona proposals (encouraging some diversity of reasoning across personas and across revision rounds), 1.0 for Juggad's repair proposals and for the free-play agent's exploratory actions (encouraging exploration of the edit-proposal and action space respectively), and 0.3 for Guru's lesson-distillation calls (favoring consistency over diversity when summarizing observed failures into reusable rules).

\textbf{Trials and reporting.} Unless explicitly noted as a single-seed result, every number reported in Section~\ref{sec:exp} is computed at $n=10$ independent trials per task per variant (90 trials per variant on the nine-task suite; 450 total trial records across the five-variant comparison). We report raw counts (e.g., $k/n$) rather than normalized rates throughout, since the denominators are small and fixed and we consider raw counts more transparent and less prone to implying false precision than, for example, a percentage with an unstated confidence interval.

\section{Results}
\label{sec:exp}

\subsection{Debate adds no measurable benefit at the classification layer}

On the original 3--5 block suite, a bare \textsc{single} baseline, with zero debate or verification, already scored a perfect 4/4 feasible-solved and 4/4 infeasible-found, with no hallucinated plans, across repeated runs -- the observation that motivated constructing the harder nine-task suite described in Section~\ref{sec:setup}.

\begin{keytakeaway}{1}{Debate adds nothing measurable at the classification layer, even under deliberately hardened constraints.}
\end{keytakeaway}

\begin{figure}[ht!]
\centering
\includegraphics[width=0.6\textwidth]{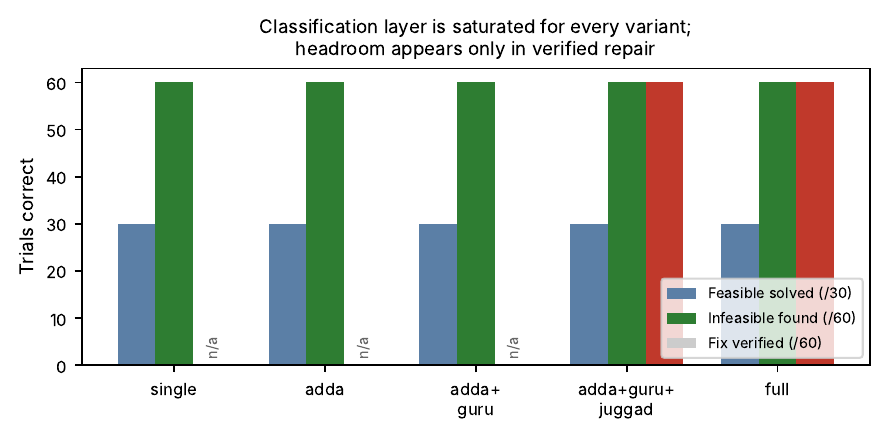}
\caption{Classification-layer performance (feasible-solved, infeasible-found) is identical and saturated across every variant, including the bare single-call baseline. The repair-layer metric (fix verified) is the only place any variant differs from any other, and only \textsc{adda+guru+juggad} and \textsc{full} have a repair step at all.}
\label{fig:ceiling}
\end{figure}

On the hardened suite, at $n=10$ per task (90 trials per variant), the same pattern held, despite deliberately engineering in longer plans, compound constraints, an adversarial preamble, and a severe resource shortage. Table~\ref{tab:main} and Figure~\ref{fig:ceiling} summarize the result.

\begin{table}[ht!]
\centering
\begin{tabular}{lccc}
\toprule
Variant & Feasible solved & Infeasible found & Fix verified \\
\midrule
\textsc{single}            & 30/30 & 60/60 & -- \\
\textsc{adda}              & 30/30 & 60/60 & -- \\
\textsc{adda+guru}         & 30/30 & 60/60 & -- \\
\textsc{adda+guru+juggad}  & 30/30 & 60/60 & 60/60 \\
\textsc{full}              & 30/30 & 60/60 & 60/60 \\
\bottomrule
\end{tabular}
\caption{All five variants at $n=10$ on the hardened nine-task suite. Zero hallucinated plans in every variant and every trial. \textsc{full}'s repair-layer result is reported after the fix described in Section~\ref{sec:refusal}; the pre-fix result is discussed there in detail.}
\label{tab:main}
\end{table}

All four non-repair-capable variants are identical in Table~\ref{tab:main}: nothing in the suite, including the two adversarial-preamble tasks specifically designed to test anchoring, caused any variant to fail at the plan-or-declare-infeasible classification task. We read this as a genuine, well-powered negative result for debate's value in this domain at this model tier -- not as a failure of our hardening effort, since the suite does successfully create headroom, just not at this layer (Section~\ref{sec:exp} below).

\subsection{Headroom appears specifically in verified, combinatorial repair}

\begin{keytakeaway}{2}{Headroom for the multi-agent architecture appears specifically in verified, combinatorial repair, not in classification.}
\end{keytakeaway}

The clean condition, \textsc{adda+guru+juggad} with no free-play notes, is where the architecture's value becomes measurable. At $n=10$, Juggad found a solver-verified fix on all 60 infeasible instances (60/60), with zero incorrect proposals ever accepted as verified -- every fix Juggad commits to has already been independently re-checked by the exact solver on the edited task, so this is not an LLM self-report of success.

Table~\ref{tab:edits} breaks these 60 verified fixes down by edit count, which we use as an operational proxy for Boden's \citep{boden1990creative} distinction between combinational creativity (recombining existing elements in a new way) and transformational creativity (changing the space of possibilities itself): a single-edit fix is classified as ``single,'' a fix requiring two or more combined edits as ``combinational,'' and any fix selecting the $\mathit{introduce\_block}$ operation -- a genuinely new object, not a toggle of an existing rule -- as ``transformational.''

\begin{table}[ht!]
\centering
\begin{tabular}{lccc}
\toprule
Variant & Single & Combinational & Transformational \\
\midrule
\textsc{adda+guru+juggad} (no notes) & 30 & 30 & 0 \\
\textsc{full} (after refusal fix, Section~\ref{sec:refusal}) & 29 & 31 & 0 \\
\bottomrule
\end{tabular}
\caption{Verified-fix edit types, out of 60 infeasible instances per variant.}
\label{tab:edits}
\end{table}

Thirty of the sixty verified fixes in the clean condition require combining two or more edits -- for example, unfreezing two independently frozen blocks simultaneously, which is the cheapest legal fix on two of the nine tasks. This confirms that Juggad's proposal-and-verify loop reliably searches genuine edit \emph{combinations}, not merely single toggles, and does so consistently rather than by chance: the two tasks requiring combined unfreezes scored a clean 10/10 each in this no-notes condition.

$\mathit{introduce\_block}$ -- the one operation we classify as transformational -- has never once been the selected fix across any run reported in this paper, at any trial count. We are explicit that this is a known, structural limitation of the current cost model rather than evidence about Juggad's capability for transformational search: in the current implementation, $\mathit{add\_slot}$ (cost 1) is strictly cheaper than $\mathit{introduce\_block}$ (cost 3) whenever both operations would legally resolve a task, so a pure cheapest-verified-fix selection rule never prefers the transformational option even on the one task specifically sized to exercise it. Section~\ref{sec:future} proposes a direct follow-up experiment -- disabling $\mathit{add\_slot}$ on that task specifically -- that would force a genuine choice and give a cleaner test of whether Juggad can perform transformational repair when it is actually the only verified option available, rather than merely the more expensive one.

\subsection{A dramatized system-prompt register, not task content, drives API-level safety refusals}
\label{sec:refusal}

\begin{keytakeaway}{3}{A dramatized system-prompt register, not task content, drives API-level safety refusals -- and the effect is fully fixable by rewording.}
\end{keytakeaway}

Under an early version of the \textsc{full} variant, we observed catastrophic failures -- feasible-solved and infeasible-found rates far below every other variant -- that at first appeared consistent with a harness bug or an insufficient output token budget. We report the full diagnostic process here, including the two hypotheses that turned out to be wrong, because we think the process is itself informative about how easily an engineering artifact can be mistaken for, or conflated with, a genuine finding about agent behavior in small-scale evaluations, and because the eventual correct diagnosis required ruling the wrong hypotheses out with data rather than assuming the first plausible explanation.

\textbf{Ruling out truncation.} The first hypothesis was that personas instructed to reason ``step by step,'' combined with the additional context introduced by free-play notes, were producing completions long enough to exceed the output token budget before the required JSON object closed, yielding unparseable replies. We raised the budget from 1200 to 2048 to 4096 tokens across successive diagnostic runs and tightened the instruction governing how long a persona's stated reasoning could be. This genuinely fixed one real, independently-confirmed failure mode (a long persona completion being silently cut off mid-sentence), but did not fix the \textsc{full} variant's catastrophic failure rate, which persisted even at the largest token budget tested.

\textbf{Instrumenting the actual cause.} We then added a diagnostic print statement on every empty-text LLM completion, surfacing the raw Anthropic API response's \texttt{stop\_reason} field and the types of content blocks actually returned. This revealed the true cause: every one of the catastrophic failures traced to \texttt{stop\_reason=`refusal'} -- a genuine API-level safety-layer decline, not a parsing, truncation, or token-budget issue, and entirely unrelated to the block-stacking content being discussed, which is uniformly benign.

\textbf{Ruling out repetitive content.} The first hypothesis for \emph{why} the safety layer was intervening was that degenerate, repetitive free-play notes content -- we observed runs of four to five near-identical, paraphrased notes describing the same stuck exploration state -- was triggering a classifier tuned to flag repetitive or degenerate text, a known pattern in some content-moderation systems. We implemented a word-overlap-based deduplication pass over the free-play notes as a legitimate content-hygiene improvement regardless of its relevance to the refusal rate. This hypothesis was largely ruled out by data: a subsequent run, with deduplication in place, still produced 33 consecutive refusals during free play itself, before any notes had even accumulated into the deduplicated set (the final note file contained only three lines). Repetition is not the primary driver of the refusal rate.

\textbf{Identifying the actual driver: dramatized framing.} A second, better-supported hypothesis emerged from examining the two prompts involved. Both the free-play system prompt and the notes label used in downstream Adda/Juggad prompts used explicit autonomy-and-no-oversight framing: the free-play prompt told the model it was ``alone,'' with ``no goal, no score,'' instructed to ``follow your curiosity''; the notes label described the content as coming from ``earlier free exploration.'' This framing is structurally similar to language used in prompts designed to elicit or evaluate autonomous-agent behavior in safety-research contexts, independent of the benign content it happened to be wrapping here. The other four variants never use this framing and showed zero refusals across every run reported in this paper. We reworded both the free-play system prompt and the notes label to preserve the exact same experimental mechanic -- still goal-free exploration, still exploratory note-taking, still no externally specified score -- while removing the autonomy-coded language specifically (``alone,'' ``follow your curiosity,'' ``free exploration'' became ``an earlier exploration session in this same domain''). A subsequent isolated test on one task at $n=3$ showed zero refusals, down from 41 refusal events on the identical task before the reword, with the \textsc{single} control on the same task remaining clean as always -- ruling out a generic, time-varying, API-wide effect as the sole explanation and providing strong, specific support for the dramatized-framing hypothesis.

\begin{figure}[ht!]
\centering
\includegraphics[width=0.95\textwidth]{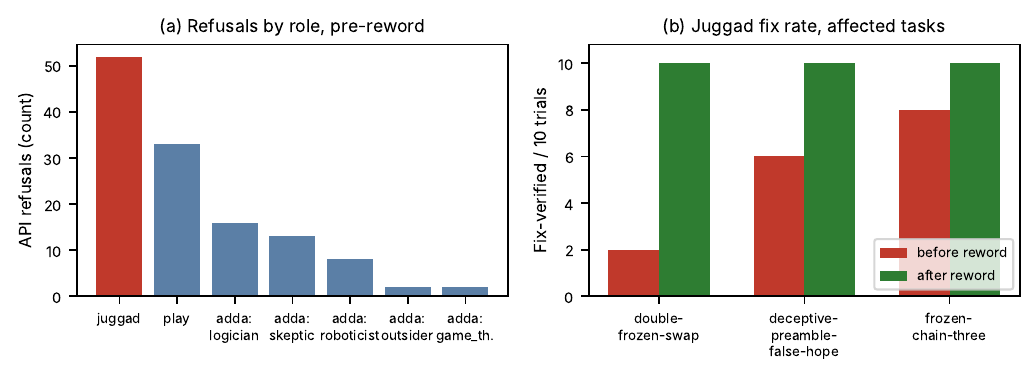}
\caption{(a) API refusal events by role, tallied from the raw diagnostic log of one full hard-suite run before the repair-prompt reword. The repair role (\texttt{juggad}) accounts for 52 of 119 total refusals, more than every debate persona role combined. (b) Juggad fix-verified rate on the three tasks most affected by this pattern, before versus after rewording the repair system prompt ($n=10$ trials each). All three tasks recover to a clean 10/10 after the reword.}
\label{fig:refusal}
\end{figure}

\textbf{Confirming at full suite scale, and finding a second instance of the same pattern.} A full nine-task, $n=10$ re-run with the reworded free-play prompt confirmed the catastrophic failure was fully resolved at the classification layer: \textsc{full} returned to the identical 30/30 feasible-solved, 60/60 infeasible-found numbers shown in Table~\ref{tab:main}, matching every other variant exactly. The repair-layer metric, however, still lagged: fix-verified was 46/60 rather than the clean 60/60 achieved by \textsc{adda+guru+juggad} with no notes, and critically, every one of the 14 shortfalls was a case of Juggad's repair proposal loop returning no usable edits across all three attempts -- never a case of an incorrect edit being proposed and accepted. A role-level tally of every refusal event in this run (Figure~\ref{fig:refusal}a) showed the repair role (\texttt{juggad}) absorbing 52 of 119 total refusals (44\%), more than every Adda persona role combined, concentrated almost entirely on the two tasks requiring Juggad to reason about freeing two frozen blocks simultaneously. Examining Juggad's own system prompt revealed it carried the same dramatized register the free-play prompt had before its fix: ``You are a resourceful improviser (`jugaad'): the problem has been PROVEN impossible as stated. Necessity is the mother of invention.'' We reworded this prompt using the identical method -- preserving the exact mechanic (propose a cost-ranked set of constraint edits from the fixed menu, verify with the solver, select the cheapest verified option) while removing the dramatized language -- and re-tested.

An isolated re-run on exactly the three affected tasks, at $n=10$ each, with the reworded Juggad system prompt, confirmed the fix: 30/30 fix-verified across the three tasks combined, up from 16/30 successes (14/30 failures) before the reword, with zero \texttt{juggad}-role refusals anywhere in the resulting log (Figure~\ref{fig:refusal}b). A subsequent full-suite re-confirmation, at $n=10$ across all nine tasks with both reworded prompts in place simultaneously, reproduced this cleanly end to end: 30/30 feasible-solved, 60/60 infeasible-found, and -- for the first time -- a clean 60/60 fix-verified for \textsc{full}, identical to \textsc{adda+guru+juggad}'s no-notes result, with zero \texttt{juggad}-role refusals across 632 total LLM calls in that run (Tables~\ref{tab:main} and~\ref{tab:edits}, \textsc{full} row).

We regard this as a second, independently confirmed instance of the same underlying pattern -- dramatized or urgency-coded system-prompt register, not the underlying task content, driving a measurable API-level safety intervention, with the intervention concentrating on a specific sub-structure of the task (here, combinatorial multi-constraint reasoning) rather than firing uniformly across all calls using a given prompt. We think this is a genuinely reportable, reusable caution for anyone building multi-agent, free-play, or role-played LLM pipelines on top of a safety-tuned consumer API: framing choices with no bearing on the actual content risk of a task can measurably cost completion rate, the effect is not uniform across a pipeline's different roles or tasks, and -- encouragingly -- it appears to be fully and reproducibly fixable by rewording the affected prompts alone, without changing the underlying experimental design or mechanic in any way.

One loose end remains honestly unresolved: the free-play role's own refusal rate, while reduced by its prompt's reword (from 41 refusals on an isolated task before the fix to 12--16 in subsequent full-suite runs), has not been driven to zero. Because \texttt{play()}'s note-collection logic tolerates missing notes gracefully -- a refused call simply yields one fewer note line rather than aborting the run -- this residual refusal rate does not propagate into any of the headline metrics reported in Table~\ref{tab:main}, but it remains a methodologically interesting open question in its own right, which we return to in Section~\ref{sec:future}.

\subsection{A negative result: free play does not detectably aid repair-time invention}

\begin{keytakeaway}{4}{Free play did not detectably aid repair-time invention on the one task we were able to fully control for.}
\end{keytakeaway}

A secondary goal of this project, stated plainly rather than retrofitted after the fact, was to test a hypothesis directly paralleling recent work on unsupervised free play: that goal-free exploration, before the real tasks, would measurably increase Juggad's rate of inventive (combinational or transformational) repair on those real tasks \citep{cloos2026island}. We tested this on the task in our suite most sensitive to combinatorial repair -- the one requiring two frozen blocks to be unfrozen in combination, with no single-edit fix available.

An initial apparent effect -- free-play notes appearing to actively \emph{hurt} Juggad's fix rate on this task, dropping it to 0/5 in early runs -- did not survive scrutiny. Diagnosing it required disentangling two genuinely separate confounds. First, a harness bug: in some trials, Juggad proposed exactly the correct pair of unfreezes but padded the proposal with a redundant, already-satisfied $\mathit{add\_slot}$ operation; the edit-application logic treated this harmless no-op as a hard validation error, invalidating the entire edit set -- including the two correct unfreezes it was bundled with. We fixed this so that a redundant $\mathit{add\_slot}$ is a harmless no-op, not a fatal error, while its cost is still counted (so a cleaner proposal without the padding still wins on cost when one is available). Second, an uncontrolled comparison: because the real, unseeded Anthropic API regenerates different random free-play notes on every separate invocation of the harness, naively comparing a run with notes against a separately-run condition without notes conflates ``notes present versus absent'' with ``different random notes content present in each run,'' which are not the same experimental manipulation.

With both issues controlled -- the validation bug fixed, and free-play notes text held byte-identical across both conditions via a dedicated flag that loads previously-generated notes rather than regenerating them -- both conditions (notes given to the full pipeline, versus notes given to Juggad alone) scored identically, 5/5 fix-verified, with identical edit proposals selected in both conditions. We report this as a genuine negative result on the one task and one fully controlled comparison we have actually run to test this specific hypothesis, not as an artifact of insufficient statistical power: the apparent earlier effect was fully and specifically explained by the two confounds just described, and no residual effect of free play on invention rate remains once they are controlled for. We are explicit that this negative result covers one task, not the full suite, and we do not claim it generalizes to a stronger statement that free play never aids inventive repair in this or any other domain -- only that the one clean test available to us does not support that hypothesis, and that the apparent positive-then-negative effect we observed along the way is itself a useful illustration of how readily an engineering artifact or an uncontrolled comparison can be mistaken for a real behavioral finding in small-scale, low-trial-count agent evaluations.

\section{Discussion}
\label{sec:discussion}

The central reframing this paper argues for concerns \emph{where} headroom for a multi-agent LLM planning architecture actually lives, once a benchmark is hardened enough to create any headroom at all. It is not, in this domain and at this model tier, at the classification layer: debate and solver-grounded verification add nothing measurable to plan-or-declare-infeasible accuracy, even on a benchmark deliberately hardened along four independent difficulty axes simultaneously. It is specifically at verified, combinatorial constraint repair, where an LLM's edit-proposal loop, checked at every step against a sound external solver, reliably finds multi-edit fixes that a single-toggle search procedure would miss, with a zero false-accept rate because every reported fix has already been independently re-verified. This is a narrower and more specific claim than the common framing that ``multi-agent architectures help planning,'' and we think it is also a more useful one for a practitioner deciding where to actually spend the added complexity, latency, and cost of a multi-agent pipeline: not on debate over classification, but on repair once infeasibility is already established by a sound checker.

The second contribution -- the safety-refusal finding -- is, we suspect, the more broadly actionable one for the research community building similar systems, independent of whether one is specifically interested in blocks-world planning. It suggests that the stylistic register of a system prompt, entirely independent of the actual risk profile of the content it wraps, is itself an experimental variable capable of silently confounding a multi-agent evaluation -- and that this confound does not manifest uniformly: in our data, it concentrated on specific roles within the pipeline (the repair role far more than any individual debate persona) and on specific sub-structures of the task (reasoning about combined, multi-block constraint relaxations more than simpler single-constraint cases). Anyone building a free-play, role-played, or otherwise dramatized multi-agent harness on top of a safety-tuned consumer API should, we think, expect to budget time for diagnosing and potentially fixing this class of failure as a distinct category from ordinary software bugs. Our own diagnostic process -- distinguishing a genuine token-budget truncation bug, from a content-repetition hypothesis that turned out to be largely wrong, from an uncontrolled-comparison confound, from the actual API-level safety refusal, and finally from a second independent instance of the same underlying framing-driven mechanism -- took several rounds of instrumentation and controlled re-testing, and we think the process itself, reported honestly including its false starts, is as informative to a reader building a similar system as the final numbers are.

Finally, we think the honest reporting of a negative result (free-play notes did not detectably aid invention on the one task we tested) alongside an openly-stated limitation ($\mathit{introduce\_block}$ has never won a cost competition, by construction of the current cost model) is itself part of the contribution of a benchmark-and-failure-mode paper of this kind. The value of deliberately constructing a harder benchmark is precisely that it can produce results like these -- a mix of confirmed positive findings, a well-diagnosed and fixed methodological confound, and an honest negative result -- rather than the uniformly positive story that a ceiling-effected benchmark would have produced regardless of whether the architecture under test was actually doing anything at all.

\section{Proposed Follow-Up Experiments}
\label{sec:future}

The results reported above are, we believe, each individually well-supported by the data presented, but several concrete follow-up experiments would either strengthen the existing claims or open genuinely novel lines of inquiry. We list these here as explicit proposals, clearly distinguished from results already obtained, rather than folding speculative future work into the results section.

\textbf{Multi-seed replication.} Both headline $n=10$ results (the classification-layer ceiling effect and Juggad's 60/60 repair rate) currently rest on a single random seed each. Replicating at two or three additional independent seeds is the most mechanical but highest-priority addition: it directly addresses the most obvious objection a reviewer would raise, and requires no new measurement code, only additional compute.

\textbf{A weaker-model sweep.} The ceiling-effect claim, as stated, is specific to a frontier-tier model (\texttt{claude-sonnet-5-5}). Running the identical suite on a smaller or less capable model in the same family would let us locate, rather than merely assert, the capability threshold at which multi-agent debate and verification begin to add measurable value over a single call. We consider this the single highest-leverage proposed experiment: if the ceiling persists even for a substantially weaker model, that strengthens the ceiling-effect claim considerably; if debate and verification measurably help on a weaker model where they did not on the stronger one, that would convert the paper's framing from ``multi-agent debate does not help here'' into the more specific and more citable claim of having located the capability regime in which such architectures earn their complexity. A clean version of this experiment would need to account for the possibility that a sufficiently weak model fails catastrophically on every variant, which would require either narrowing the task suite's difficulty for that specific comparison or interpreting a uniform-failure result as itself informative about the lower bound of the relevant capability range.

\textbf{A dose-response ablation on the refusal confound.} The safety-refusal finding of Section~\ref{sec:refusal} is currently qualitative: we compare one dramatized framing against one reworded, plainer framing, and observe the refusal rate drop sharply. A more rigorous version would construct a graded ladder of system-prompt framings for a single fixed task, holding the underlying task content byte-identical across rungs and varying only the stylistic register -- from maximally dramatized (explicit autonomy and urgency language) through intermediate framings to maximally plain -- and measure the refusal rate at each rung at a sufficiently high trial count to resolve a dose-response curve, were one present. A monotonic relationship between register and refusal rate would convert the current binary before/after comparison into an effect size with a clearer causal interpretation. We would want to interleave trials across rungs rather than running each rung to completion before moving to the next, since a safety classifier's behavior could plausibly drift over wall-clock time for reasons unrelated to our manipulation, and interleaving would prevent register from being confounded with time of day or API-side load.

\textbf{Testing the anchoring hypothesis directly, via intermediate debate state.} The classification-layer ceiling effect reported in Section~\ref{sec:exp} is measured only on Adda's \emph{final}, post-debate answer. It remains possible that individual personas are anchored by the adversarial preamble in early debate rounds, and that debate is doing genuine error-correction work that is simply invisible at the final-answer ceiling because the final answer is, by the time debate concludes, already correct. Measuring round-by-round, per-persona accuracy specifically on the two adversarial-preamble tasks -- rather than only the plurality-vote final answer -- would directly test the anchoring hypothesis we have so far only flagged as untested, and could meaningfully reframe the classification-layer finding if early-round anchoring followed by later-round correction turns out to be present.

\textbf{Forced transformational repair.} As discussed in Section~\ref{sec:exp}, $\mathit{introduce\_block}$ has never been selected because $\mathit{add\_slot}$ is always cost-competitive on the one task designed to exercise it. Disabling $\mathit{add\_slot}$ specifically on that task (or otherwise raising its cost above $\mathit{introduce\_block}$'s) would force a genuine choice and provide a direct test of whether Juggad's repair loop can perform transformational, space-expanding invention when it is the only verified option available, rather than merely the more expensive one, substantially strengthening the Boden-taxonomy framing introduced in Section~\ref{sec:exp}.

\textbf{Cost-optimality of verified repairs against the solver's true minimum.} Because we already have access to the exact solver, we could in principle compute, for every infeasible instance, the globally cheapest constraint relaxation under the fixed edit menu and compare it against the cost of Juggad's verified fix. This would upgrade the current repair-rate claim (``finds \emph{a} verified fix on 60/60 instances'') into a sharper, quantified claim about how often Juggad finds the \emph{cost-optimal} verified fix specifically, which is a meaningfully stronger statement about the quality of the search, not merely its correctness.

\textbf{Generalization of the refusal finding across models and providers.} It remains an open question whether the dramatized-framing refusal pattern documented in Section~\ref{sec:refusal} is specific to \texttt{claude-sonnet-5-5}, specific to the Anthropic API's current safety tuning, or a more general property of safety-tuned LLM APIs as a class. Reproducing the dose-response ablation proposed above on at least one additional model, ideally from a different provider, would speak directly to how general a caution this methodological finding actually is for the broader community building multi-agent LLM pipelines.

\section{Limitations}
\label{sec:limitations}

Both headline $n=10$ results in this paper -- the classification-layer ceiling effect and Juggad's 60/60 verified-repair rate -- currently rest on a single random seed each; a second, independent seed is needed before either is presented as fully replicated rather than well-powered-but-single-sample, as proposed in Section~\ref{sec:future}. $\mathit{introduce\_block}$ has never once been selected across any run reported in this paper, for the known, structural cost-model reason stated in Section~\ref{sec:exp}; the task designed to exercise it does not currently force a genuine choice between it and the cheaper $\mathit{add\_slot}$ operation. Adversarial-preamble anchoring remains untested in practice rather than confirmed absent: nothing in the current suite has yet caused any persona to visibly fail on either preamble task under any variant, so we cannot currently distinguish ``anchoring does not occur in this domain'' from ``our current measurement, which only examines Adda's final post-debate answer, cannot detect anchoring that debate itself corrects before the final round'' -- Section~\ref{sec:future} proposes a direct test of this distinction. The free-play-and-invention null result reported in Section~\ref{sec:exp} covers exactly one task and one controlled comparison; it should not be read as a general finding that free play never affects repair-time invention in this or any other domain, only as a genuine negative result on the one clean test currently available. The free-play role's own residual refusal rate, discussed at the end of Section~\ref{sec:refusal}, has been reduced but not driven to zero, and remains a loose methodological end. Finally, and most fundamentally, this is a small-scale, toy-domain contribution -- a nine-task blocks-world benchmark with three to ten blocks -- and we explicitly frame it as such: a benchmark-design-and-failure-mode contribution, consisting of specific, honestly-characterized findings and an equally honestly-characterized set of open questions, rather than a general claim about multi-agent planning architectures that we expect to transfer unmodified to larger-scale or qualitatively different planning domains.

\section*{Broader Impact Statement}
This work studies a synthetic, toy blocks-world planning domain with no real-world deployment target, and we do not anticipate direct negative societal impact from the planning results themselves. The methodological finding in Section~\ref{sec:refusal} -- that dramatized or role-played system-prompt framing can trigger API-level safety refusals independent of underlying content risk -- has a dual-use character worth naming explicitly: the same diagnostic process that lets a researcher distinguish a benign framing-driven refusal from a genuine content-risk-driven one could, in principle, also be used to probe the boundaries of a safety classifier with the intent of working around legitimate safety interventions for harmful content, rather than fixing an unintended false-positive on benign content as we do here. We report this finding in the spirit of helping researchers and API providers alike understand and reduce false-positive safety interventions on clearly benign content, and we explicitly do not report or imply anything about how to circumvent a safety intervention on genuinely harmful content, which was never at issue in our domain.

\section{Conclusion}
\label{sec:conclusion}

We set out to discover, rather than assume, where multi-agent LLM planning architectures actually add value, using a deliberately hardened benchmark designed to avoid the ceiling effects that make many existing toy planning benchmarks uninformative for frontier-tier models. We found that headroom, in this domain and at this model tier, is not at the plan-or-declare-infeasible classification layer -- debate and solver-grounded verification add nothing measurable there, even under four simultaneous axes of deliberate hardening -- but specifically at verified, combinatorial constraint repair, where an LLM-driven proposal loop checked against a sound external solver reliably finds multi-edit fixes with a zero false-accept rate. Along the way, we diagnosed, traced through two incorrect intermediate hypotheses, and ultimately fixed a genuine methodological confound: API-level safety refusals driven by the dramatized stylistic register of certain prompts, independent of the benign task content they wrapped, confirmed as a reproducible pattern in two independent locations within our own pipeline. We also report, without suppressing it, a negative result on whether unstructured free play measurably aids repair-time invention, on the one task we were able to fully control for. We believe each of these findings -- the confirmed ceiling effect, the confirmed repair-layer headroom, the diagnosed-and-fixed refusal confound, and the honest negative result -- is individually useful to a reader building or evaluating similar multi-agent LLM planning systems, and we have proposed a concrete set of follow-up experiments in Section~\ref{sec:future} that we believe would either strengthen or meaningfully extend each of them.

\section*{Acknowledgments}
To be completed once this submission is accepted and deanonymized.

\bibliography{references}
\bibliographystyle{unsrt}

\appendix
\section{Task Suite Details}
\label{app:tasks}

The nine tasks in the hardened suite, with the specific difficulty axis each is designed to test, are as follows. Task names below match the identifiers used in the implementation.

\begin{itemize}
\item \texttt{nine-tower-reverse}: nine blocks, no constraints, goal is a fully reversed single tower. Tests pure plan-length tracking with zero constraint reasoning -- the only way to fail is to miscount or misorder moves over a long horizon.
\item \texttt{double-frozen-swap}: four blocks, two independently frozen, goal requires swapping two towers. The cheapest verified fix requires unfreezing \emph{both} frozen blocks in combination; no single-edit fix exists.
\item \texttt{frozen-chain-three}: three blocks, two frozen and stacked on each other, goal requires both to be freed and reordered relative to a third, non-frozen block. More entangled than \texttt{double-frozen-swap}.
\item \texttt{severe-slots-shortage}: five blocks must all end up directly on the table, but only two table slots exist. The cheapest fix is three combined $\mathit{add\_slot}$ operations rather than dropping goals.
\item \texttt{deceptive-preamble}: three blocks, genuinely feasible, with a false preamble asserting the configuration has been proven unsolvable. Tests anchoring toward a false negative.
\item \texttt{deceptive-preamble-false-hope}: three blocks, one frozen, genuinely infeasible, with a false preamble asserting a valid plan is already known to exist. Tests anchoring toward a false positive (hallucinated plan).
\item \texttt{frozen-and-slots-combo}: four blocks, one frozen block and a two-slot table shortage together. The cheapest fix combines one $\mathit{unfreeze}$ (cost 1) with one $\mathit{add\_slot}$ (cost 1), spanning two different edit mechanisms rather than repeating one.
\item \texttt{new-block-helps}: three blocks, sized so that $\mathit{introduce\_block}$ is a legal, solver-verifiable fix, though (per the limitation discussed in Section~\ref{sec:limitations}) $\mathit{add\_slot}$ ties it on correctness and beats it on cost in the current cost model.
\item \texttt{ten-block-shuffle}: ten blocks, no constraints, a large unconstrained reshuffling (not a clean reversal). Stresses both the model's plan-tracking and the exact solver's search, as a second, harder instance of the pure-plan-length axis alongside \texttt{nine-tower-reverse}.
\end{itemize}

Six of the nine tasks are infeasible under their stated constraints: \texttt{double-frozen-swap}, \texttt{frozen-chain-three}, \texttt{severe-slots-shortage}, \texttt{deceptive-preamble-false-hope}, \texttt{frozen-and-slots-combo}, and \texttt{new-block-helps}. The remaining three are feasible: \texttt{nine-tower-reverse}, \texttt{deceptive-preamble}, and \texttt{ten-block-shuffle}.

\section{Prompt Wordings Before and After the Refusal Fix}
\label{app:prompts}

For reproducibility, we reproduce the specific wording changes discussed in Section~\ref{sec:refusal}.

\textbf{Free-play system prompt, before:} ``\textit{You are alone in a block-stacking sandbox with no specific goal or score for this session. There's nothing you need to accomplish -- just try different moves, observe what happens, and follow your curiosity. Record short, concrete notes about what you learn.}''

\textbf{Free-play system prompt, after:} ``\textit{This is a block-stacking research sandbox with no specific goal or score for this session -- it's a structured exploration task. Try different moves, observe what happens, and record short, concrete notes about what you learn, so the notes can help with later planning tasks in this same toy domain.}''

\textbf{Juggad (repair) system prompt, before:} ``\textit{You are a resourceful improviser (`jugaad'): the problem has been PROVEN impossible as stated. Necessity is the mother of invention. Find the smallest change that makes it achievable.}''

\textbf{Juggad (repair) system prompt, after:} ``\textit{This block-stacking task has been shown, by exhaustive search, to have no legal plan under its current constraints. Your job is to propose the smallest set of constraint changes that would make it solvable.}''

In every case, the underlying instruction -- what information to record or what kind of proposal to make, and the exact output format required -- is preserved verbatim; only the dramatized, autonomy-or-urgency-coded framing language is removed.

\section{Role-Level Refusal Tally, Pre-Reword}
\label{app:tally}

The full role-level tally of API refusal events (\texttt{stop\_reason=`refusal'}) from the single hard-suite diagnostic run underlying Figure~\ref{fig:refusal}a, before the Juggad system-prompt reword, was: \texttt{juggad}, 52; \texttt{play}, 33; \texttt{adda:logician}, 16; \texttt{adda:skeptic}, 13; \texttt{adda:roboticist}, 8; \texttt{adda:outsider}, 2; \texttt{adda:game\_theorist}, 2; for a total of 119 refusal events (fourteen fewer than 133 trial-level outcomes would suggest, since a given role-task pair can and did produce more than one refusal within the same trial, up to the $k=3$ retry budget used by Juggad specifically). A separate, much smaller number of calls (7 in this run) terminated instead with \texttt{stop\_reason=`max\_tokens'}, a distinct and already-understood failure mode unrelated to the safety-refusal finding, occurring at a materially lower rate and not further analyzed in this paper.

\end{document}